\documentclass[journal]{IEEEtran}

\usepackage[ left=0.625in, top=0.75in, right=0.75in, bottom=1.22in, headsep=0.25in, headheight=20pt, heightrounded, letterpaper] {geometry}
\usepackage[utf8]{inputenc}
\usepackage{lipsum}
\usepackage{comment}
\usepackage{xfrac}  

\usepackage{lipsum,microtype}
\usepackage{authblk}
\usepackage[ruled,vlined]{algorithm2e}
\usepackage{amsmath, nccmath}
\usepackage{geometry}
\usepackage{tabularx}
\usepackage{booktabs}
\usepackage{setspace}
\usepackage[labelfont=bf,format=plain,justification=raggedright,singlelinecheck=true]{caption}
\usepackage{mathtools}
\usepackage{amssymb}
\usepackage{float}
\usepackage{caption}
\usepackage{svg}
\usepackage[normalem]{ulem}
\usepackage{graphicx}
\graphicspath{{./Fig/}} 

\usepackage[ruled,vlined]{algorithm2e}
\usepackage{cite}
\newcounter{mycounter}
\usepackage{fancyhdr}
\usepackage{textcomp}
\usepackage{blindtext}
\usepackage{optidef}
\usepackage{subcaption} 
\usepackage{multirow}
\usepackage{longtable}
\usepackage{pifont}
\usepackage{amsthm}

\usepackage{fancyhdr}
\usepackage{textcomp}
\usepackage{blindtext}

\title{Towards Transparent Semantic Communications:\\ The Role of Explainable AI and VLMs in 6G}
\author{Shavbo Salehi\IEEEauthorrefmark{1}, \textit{Student Member, IEEE}, Pedro Enrique Iturria-Rivera\IEEEauthorrefmark{2}, Medhat Elsayed\IEEEauthorrefmark{2}, Majid Bavand\IEEEauthorrefmark{2}, Yigit Ozcan\IEEEauthorrefmark{2}, Melike Erol-Kantarci\IEEEauthorrefmark{1}, \textit{Fellow, IEEE}\\

\IEEEauthorblockA{\IEEEauthorrefmark{1}\textit{School of Electrical Engineering and Computer Science, University of Ottawa, Ottawa, Canada}}\\
\IEEEauthorblockA{\IEEEauthorrefmark{2}\textit{Ericsson Canada Inc., Ottawa, Canada}}\\
\IEEEauthorblockA{Emails: \{ssale038, melike.erolkantarci\}@uottawa.ca, \\\{pedro.iturria.rivera,medhat.elsayed,majid.bavand, yigit.ozcan\}@ericsson.com}}

\date{}

\begin{document}

\twocolumn

\maketitle
\begin{abstract}

Semantic communication represents a paradigm shift beyond Shannon's theory on channel capacity by prioritizing the transmission of task-relevant meaning rather than raw bits, thereby facilitating the transition to sixth-generation (6G) networks through improved spectral efficiency and reduced latency. In parallel, artificial intelligence (AI), driven by generative models, large language models (LLMs), and vision-language models (VLMs), is rapidly reshaping wireless system design, enabling significant advances in resource allocation, channel estimation, and the emergence of AI-native air interfaces. While these AI-driven methods have profoundly enhanced wireless communications and semantic communication frameworks, they often operate as a black-box, limiting the ability to interpret how semantic information is extracted, represented, and affected during transmission. This lack of transparency not only constrains interpretability but also hinders debugging, trustworthiness, and standardization, particularly under channel impairments and varying signal-to-noise conditions. Explainable AI (XAI) has therefore emerged as a key enabler to address these challenges. In this paper, we examine the role of XAI in encoder-side of semantic communication, highlighting how methods ranging from lightweight post-hoc analysis to mathematically rigorous techniques can improve semantic encoding, feature prioritization, and transmission strategies. Furthermore, we discuss key XAI evaluation metrics for semantic communication, including fidelity, consistency, counterfactual validity, concept alignment, and formal verification measures.
\end{abstract}


\section{Introduction}

The vision of sixth-generation (6G) wireless systems is centered on the design of artificial intelligence (AI), where AI is integrated into all communication processes to enable intelligent, adaptive, and context-aware operation \cite{sun2025advancing}. Recent advances in AI, including generative models, large language models (LLMs), and emerging agentic paradigms, transform wireless system functionalities in resource allocation, network slicing, and distributed decision-making. Despite these promising developments, many AI-driven communication mechanisms rely on complex and opaque models, limiting interpretability and raising concerns about robustness, generalization, and trustworthiness in wireless environments \cite{wang2024explainable}. These challenges highlight a critical gap between the performance gains offered by AI and the practical requirements for a reliable and transparent deployment in future wireless systems. 

In parallel, for emerging 6G use cases such as holographic telepresence and machine-centric communications, the classical Shannon communication paradigm, which focuses on the accurate transmission of bits without considering their underlying meaning, may become inadequate \cite{ma2023task}. These applications generate massive volumes of data, although only a subset is relevant to the intended task. For this reason, task-oriented designs demonstrate the ability to reduce unnecessary data transmission while maintaining end-user performance \cite{ma2023task}. Semantic communication provides this capability by prioritizing the transmission of task-relevant information rather than raw data, enabling substantial reductions in communication overhead \cite{salehi2025genai}. Scalable extraction schemes address this by selectively transmitting key features of interest while compressing task-irrelevant data \cite{fu2023scalable}. In parallel, generative AI-based approaches enable the reconstruction of high-quality signals from compact representations, lowering communication overhead in applications for text, image, and video transmission \cite{LLM_T5,salehi2025genai}. Although semantic communication holds significant promise for meeting 6G requirements, the fundamental mechanisms governing semantic extraction, representation, and robustness under channel impairments remain insufficiently explored.

To address these challenges, explainable AI (XAI) provides tools for interpreting AI-driven systems \cite{zhang2023xaiwireless}, revealing how semantic features are selected, how meaning is preserved or degraded during transmission, and how models respond to varying channel conditions \cite{liu2024explainable}. For example, feature-level analysis clarifies how models prioritize relevant information in text and image transmission \cite{liu2024explainable}, knowledge-graph-based semantic representations enhance interpretability and generalization \cite{zhang2025knowledge, ma2023task}, and explainability-driven decision-making improves transparency in network resource management and orchestration \cite{salehi2025prioritized, wang2025trustworthy}. However, these efforts are typically developed independently of semantic communication mechanisms, rely mainly on post-hoc explanations, and are not tightly integrated with the communication framework itself.

Motivated by these challenges, we provide a perspective on the role of XAI in semantic communication for 6G systems. Although prior work has surveyed XAI for wireless communications \cite{wang2024explainable,sun2025advancing,zhang2023xaiwireless} and explored specific semantic communication applications \cite{ma2023task,liu2024explainable,wang2025trustworthy}, a unified perspective connecting semantic communication architectures, explainability methods and practical validation remains limited. 
In this paper, we propose a communication-centric framework that (i) organizes existing and emerging XAI techniques into six complementary approaches for analyzing semantic communication, with VLM-based explanations providing human-centric natural-language interpretation; (ii) connects explainability metrics and outputs to concrete communication functions, and (iii) demonstrates their complementary roles through a proof-of-concept case study at the semantic encoder level. 
In particular, we examine how XAI methods, from feature attribution to language-grounded explanations, support semantic processing, while discussing how explainability informs adaptation to changing channel conditions and resource-constrained deployment.


\section{Fundamental Principles of Semantic Communication}

\subsection{Semantic communication and XAI-enhanced framework}
\begin{figure}
    \centering
    \includegraphics[width=1\linewidth]{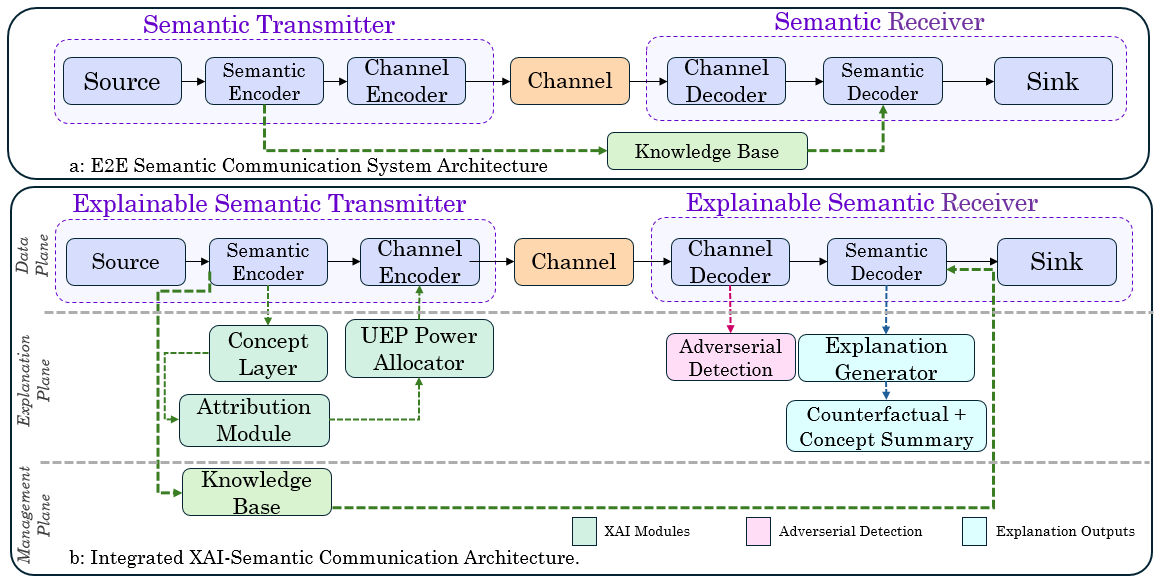}
    \caption{Semantic communication architecture. 
    }
    \label{fig:Semcom_Definition}
    \vspace{-0.3cm}
\end{figure}


Semantic communication in 6G shifts the paradigm from bit-level transmission to meaning-aware, task-driven information exchange. Unlike conventional Shannon-based systems optimizing bit error rate (BER) and throughput, semantic communication identifies and encodes only task-relevant information—critical for handling massive multimodal data where most bits are redundant. As shown in Fig.~\ref{fig:Semcom_Definition}a, a semantic encoder extracts compact representations for transmission, which the receiver reconstructs to execute tasks. Furthermore, a shared knowledge base of pretrained models and contextual priors allows the receiver to infer degraded details, substantially lowering communication overhead.

Despite its potential for 6G wireless networks, semantic communication remains largely opaque in how semantic features are extracted, prioritized, and preserved. XAI can improve this transparency by providing explanations at different stages of communication. Fig.~\ref{fig:Semcom_Definition}b extends the baseline architecture by incorporating explainability mechanisms at different stages of communication. At the transmitter, attribution and concept-based methods identify important input features and semantic representations, while their importance can support UEP by prioritizing semantically critical information. At the receiver, explainability mechanisms can identify inconsistencies in semantic representations and provide insight into how meaning has been reconstructed or altered. Explainability can therefore be considered at multiple levels of semantic communication: the semantic encoder, where it reveals which input features and concepts are retained; the channel encoder and decoder, where it can characterize the impact of transmission and coding on semantic representations; the semantic decoder, where it can explain how received representations are converted into task-relevant meaning; and the end-to-end (E2E) system, where it assesses the preservation of intended meaning. In this work, we present an experimental case study focusing on explainability at the semantic encoder level.

\subsection{Modalities in Semantic Communication}

\begin{figure*}
    \centering
    \includegraphics[width=1\linewidth, height=0.42\textheight, keepaspectratio]{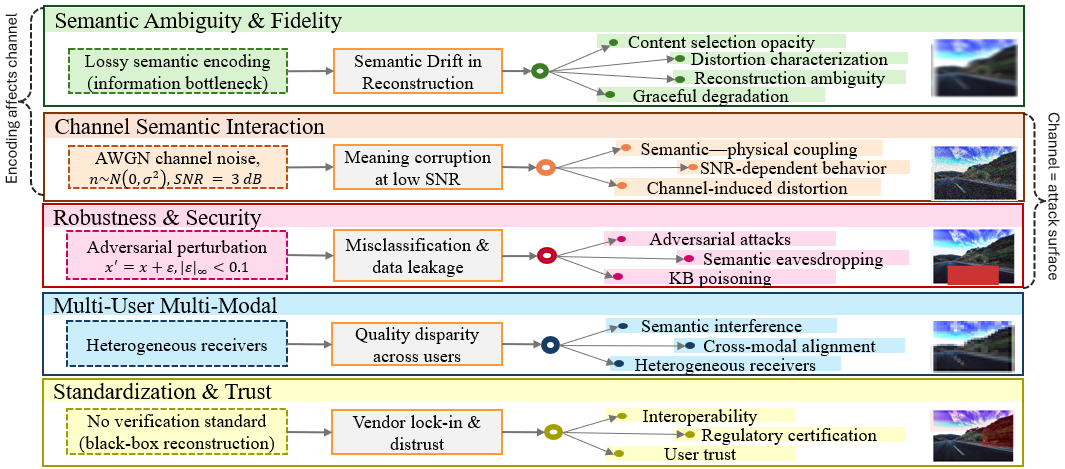}
    \caption{Semantic Communication Challenges}
    \label{fig:SemCom_Chall}
        \vspace{-0.4cm}
\end{figure*}



Following the semantic communication framework and the integration of explainability across its functional layers, the nature of the source data is another important consideration. Practical 6G applications involve various modalities, including text, images, speech, video, multimodal streams, and three-dimensional data. Each modality has different structural properties, redundancy, and semantic requirements, which influence the design of semantic encoders, communication strategies, and explainability mechanisms. Text-based systems use transformer architectures and LLMs to capture sentence-level semantics and exploit language priors for efficient transmission \cite{LLM_T5}. Image-based systems employ E2E encoders or generative models with semantic priors to exploit spatial redundancy \cite{salehi2025genai}. Speech systems combine convolutional and attention-based models to preserve phonetic and semantic information, while video systems exploit temporal redundancy through temporal modeling or generative reconstruction \cite{salehi2025genai}. Multimodal systems align heterogeneous data through shared semantic spaces or cross-attention, whereas three-dimensional systems encode unstructured point clouds. These differences also shape the choice of XAI techniques, such as token-level attribution, spatial saliency, temporal analysis, and cross-modal reasoning.

\subsection{Performance Metrics and Evaluation}

Shifting from bit-level to semantic communication replaces traditional symbol-level metrics (e.g., BER, throughput) with task-oriented evaluations like task success, semantic similarity, and contextual relevance. However, assessing semantic performance is challenging because these metrics depend heavily on application domains, data modalities, and prior receiver knowledge. Lacking universal definitions and standardized benchmarks, semantic metrics struggle with system comparison and the subjective nature of semantic relevance.

\section{Fundamental Challenges in Semantic Communication}

\subsection{Semantic Representations and Explainability Functionality}

\begin{figure*}
    \centering
    \includegraphics[width=1\linewidth, height=0.43\textheight, keepaspectratio]{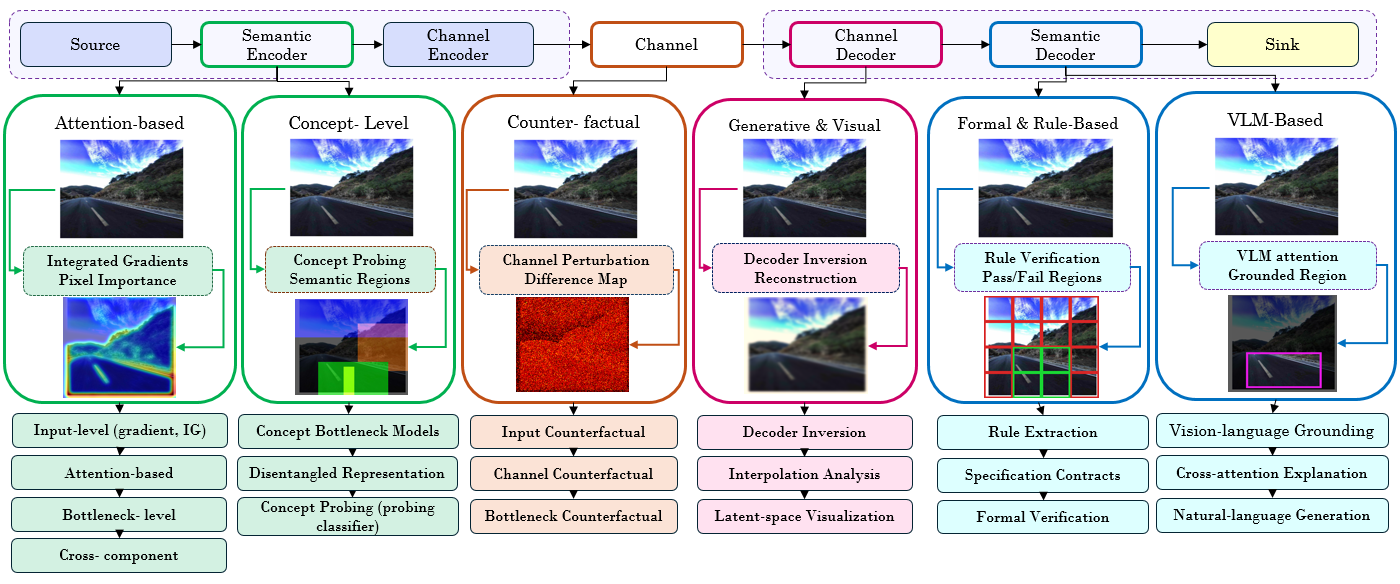}
    \caption{XAI for semantic communication}
    \label{fig:XAI_semcom}
        \vspace{-0.4cm}
\end{figure*}

Although semantic communication offers significant advantages, it introduces new complexities arising from interactions among data semantics, AI models, and wireless environments. A central challenge is opaque semantic encoding: the system implicitly prioritizes information, making it difficult to verify critical content preservation, explain inconsistent behaviors, or trace errors to specific components. Moreover, semantic distortion is context-dependent and, unlike measurable BER, varies with task, modality, and user expectations, complicating standardized evaluation.

Fig. \ref{fig:SemCom_Chall} summarizes the main challenges facing semantic communication systems in five interconnected dimensions. Semantic ambiguity and fidelity arise from opaque content selection, complex distortion mechanisms, reconstruction uncertainty, and the difficulty of achieving graceful degradation under adverse channel conditions. The semantic interaction of the channel further complicates the behavior of the system, as semantic extraction and adaptation of the physical-layer are tightly coupled, often resulting in signals-to-noise ratio (SNR)-dependent strategies and uneven corruption of semantic features. Robustness and security remain critical concerns, particularly in the presence of adversarial attacks, semantic eavesdropping, and knowledge base poisoning. In multi-user and multimodal settings, additional challenges emerge, including semantic interference, cross-modal alignment, and reliable communication among heterogeneous receivers with diverse capabilities and knowledge bases. Finally, standardization and trust are essential for practical deployment, requiring interoperable semantic interfaces, certifiable reliability for safety-critical applications, and strong user confidence in the faithful preservation of intended meaning.

\subsection{Explainable AI for semantic communication}
\label{subsection:XAI-SemCom}

XAI provides a structured framework to improve transparency and trust in semantic communication by inspecting and validating semantic transformations. Fig. \ref{fig:XAI_semcom} organizes these techniques into six complementary categories. Attention-based methods identify key input or latent features that influence transmission, while concept-level approaches probe interpretable concepts within the semantic bottleneck. Counterfactual methods assess sensitivity to input, channel, or latent perturbations, whereas generative and visual techniques explore latent spaces and reconstruction performance. Furthermore, formal and rule-based approaches establish verifiable representations of semantic behavior. Finally, VLM-based methods ground representations into human-interpretable concepts and generate natural-language explanations of semantic preservation and degradation. Using a BLIP-2/LLaVA-style VLM architecture \cite{li2023blip}, a vision encoder and cross-attention module link visual patches to semantic representations for explanation. Unlike pixel-level attribution maps requiring expert analysis, VLMs offer concept-level, natural-language insights, though performance remains tied to underlying model grounding. Together, these approaches ensure transparent, robust and trustworthy semantic communication. The six approaches differ in their explanatory objectives and practical requirements: attribution identifies influential features; concept probing examines semantic preservation; counterfactual analysis reveals sensitivity to perturbations; generative methods visualize reconstruction and channel degradation; rule extraction supports interpretable auditing; and VLM-based methods provide natural-language explanations. Their suitability depends on the task, desired explanation, and computational budget, motivating future comparisons of explanation effectiveness, computational cost, and deployment requirements.

\subsection{Performance–Explainability Trade-Off}

Despite the advantages of XAI in semantic communication, evaluating system performance remains challenging. In this paper, we classify the XAI evaluation methods into six complementary metrics across three categories. First, fidelity and consistency assess whether explanations accurately identify semantically important features and remain stable under channel variations. Second, counterfactual and concept metrics evaluate whether counterfactual perturbations yield intended semantic shifts and how effectively identified concepts capture decision-making. Third, generative and formal metrics measure semantic reconstruction quality and the extent to which system properties can be formally verified. Together, these metrics provide a quantitative benchmark for XAI techniques, ensuring that explanations are accurate, robust, meaningful, and reliable. Integrating XAI also introduces method-dependent computational and latency trade-offs in resource-constrained networks. While attribution, counterfactual, and foundation-model methods incur high inference overhead, limiting their use to offline analysis or periodic invocation, concept probes and extracted rules execute with minimal runtime complexity, making them suitable for real-time edge monitoring.

\section{Experimental Validation: Six XAI Families Applied to Lane Detection}
\label{sec:xai_experiments}

In this section, we apply six post-hoc XAI methods to a practical semantic communication task using a road-scene image from the Multi-Agent Perception and Lane Mapping (MAPLM) dataset. We employ a lightweight autoencoder featuring a two-layer fully connected encoder with a 64-dimensional bottleneck and a mirrored decoder. Additive white Gaussian noise (AWGN) is injected at signal-to-noise ratios (SNRs) of 5, 20, and 30~dB, with a consistent lower-center heuristic lane mask applied across all evaluations. Designed to illustrate encoder transparency and decision-making mechanics, this proof-of-concept setup serves as an architectural demonstration rather than a dataset-wide evaluation.

\subsection{Semantic Attribution via Integrated Gradients}

Attribution methods explain semantic communication by identifying input regions that most strongly influence the encoder's bottleneck representation and final reconstruction. Integrated Gradients \cite{sundararajan2017axiomatic} computes pixel-level attributions by accumulating gradients along a path from a zero baseline to the input image, revealing which features the encoder prioritizes. We compute the lane attribution fraction (LAF), defined as the proportion of total attribution magnitude located within the ground-truth lane mask relative to the entire scene. Our experiment yields an LAF of 29.2\%, indicating that the encoder allocates meaningful, but not dominant, capacity to the lane region while distributing attention across other elements (e.g., sky, vegetation, and road surface). Fig.~\ref{fig:xai_f1} shows the attribution heatmap overlaid on the input image, along with reconstructions at SNRs of 20\,dB and 5\,dB.
\subsection{Concept-Level Probing}

Concept-based methods investigate whether semantically meaningful concepts are explicitly represented within the latent bottleneck. Concept probing trains linear classifiers (logistic regression) on the bottleneck representation to test whether specific semantic concepts are preserved by the encoder. 
For each $8 \times 8$ image patch, we compute a differential encoding. This captures each patch's contribution to the bottleneck. We define five concept labels from pixel statistics: road surface (dark asphalt), lane markings (bright lines), sky (blue-dominant), vegetation (green-dominant), and a random control. As presented in Fig.~\ref{fig:xai_f2}, the probing results show that the encoder preserves the road surface (accuracy 0.85) and sky (0.90) well, but discards fine-grained lane markings (0.45) and vegetation (0.10). The random control achieves 0.45 (near chance), validating the method. The concept completeness score (CCS) is CCS~$= 0.575$, computed as the mean classification accuracy across all genuine (non-control) target concepts, indicating moderate preservation of the concept. The semantic fidelity of explanations (SFE) is SFE~$= 0.706$, representing the spatial overlap ratio between the lane probe's activation mask and the ground-truth lane region, which shows that the lane-concept probe focuses primarily on the actual lane region.
\subsection{Counterfactual Explanations}

Counterfactual methods \cite{wachter2017counterfactual} reveal causal relationships by examining how controlled changes in latent representation affect the reconstructed semantics. Individual bottleneck dimensions are systematically perturbed to identify which latent variables most strongly influence semantic reconstruction. This analysis identifies the latent variables that most strongly influence lane semantics. The three dimensions most sensitive to the lane are $z[0]$, $z[18]$, and $z[49]$. Varying the most influential dimension produces clear and interpretable changes in road contrast, lane visibility, and sky brightness, confirming its semantic role. The counterfactual validity rate (CVR) reaches 1.0, defined as the ratio of perturbed dimensions that successfully trigger a lane-region modification above a noise-floor threshold relative to the total tested dimensions, indicating that every perturbation tested yields a valid and meaningful semantic change. Fig.~\ref{fig:xai_f3} visualizes these latent-space interventions and their effects.

\subsection{Generative and Visual Explanations}

\begin{figure*}[!ht]
\centering
\begin{subfigure}[t]{0.43\textwidth}
    \centering
    \includegraphics[width=\textwidth]{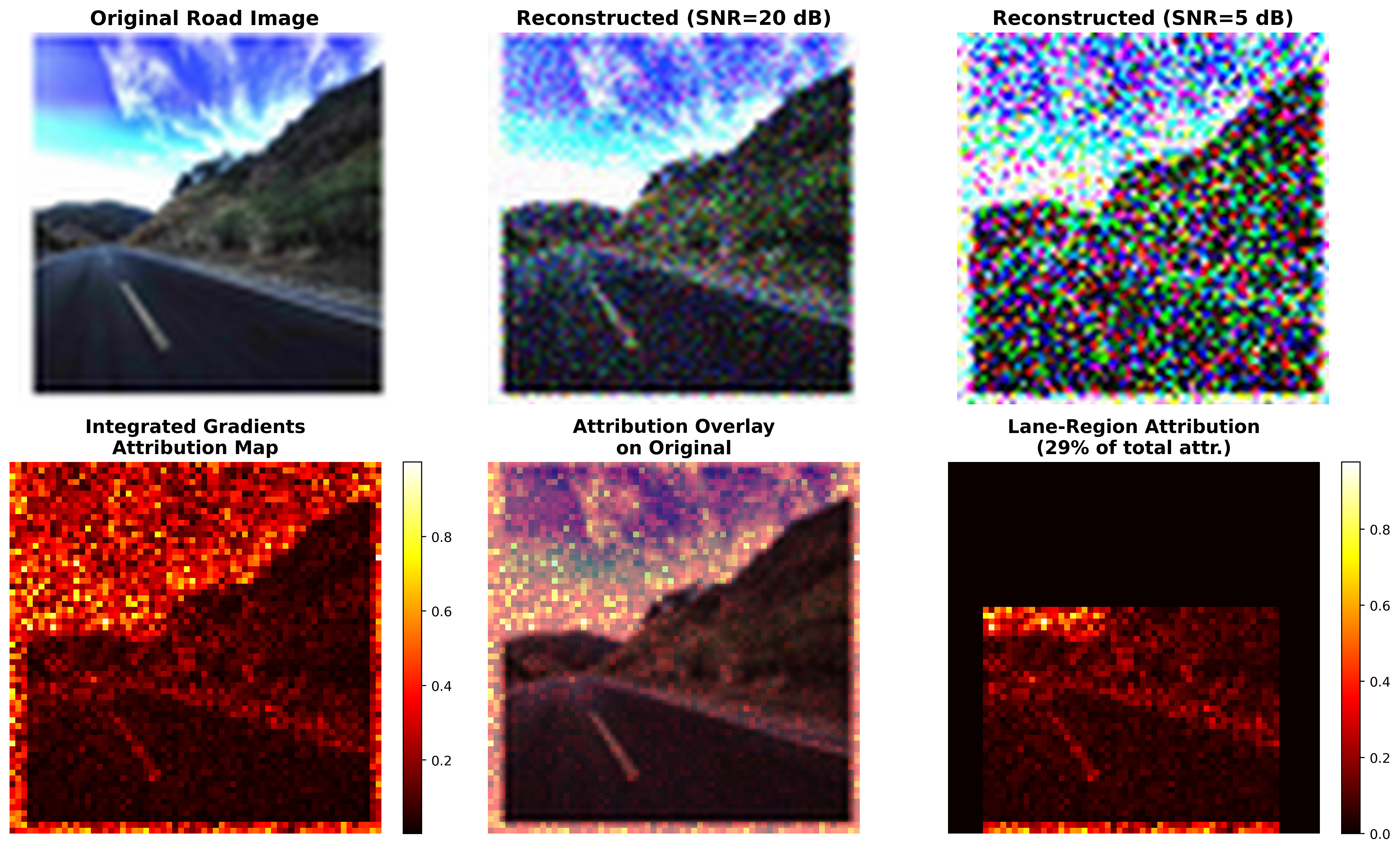}
    \caption{Integrated Gradients highlighting lane-relevant regions.}
    \label{fig:xai_f1}
\end{subfigure}
\hfill
\begin{subfigure}[t]{0.43\textwidth}
    \centering
    \includegraphics[width=\textwidth]{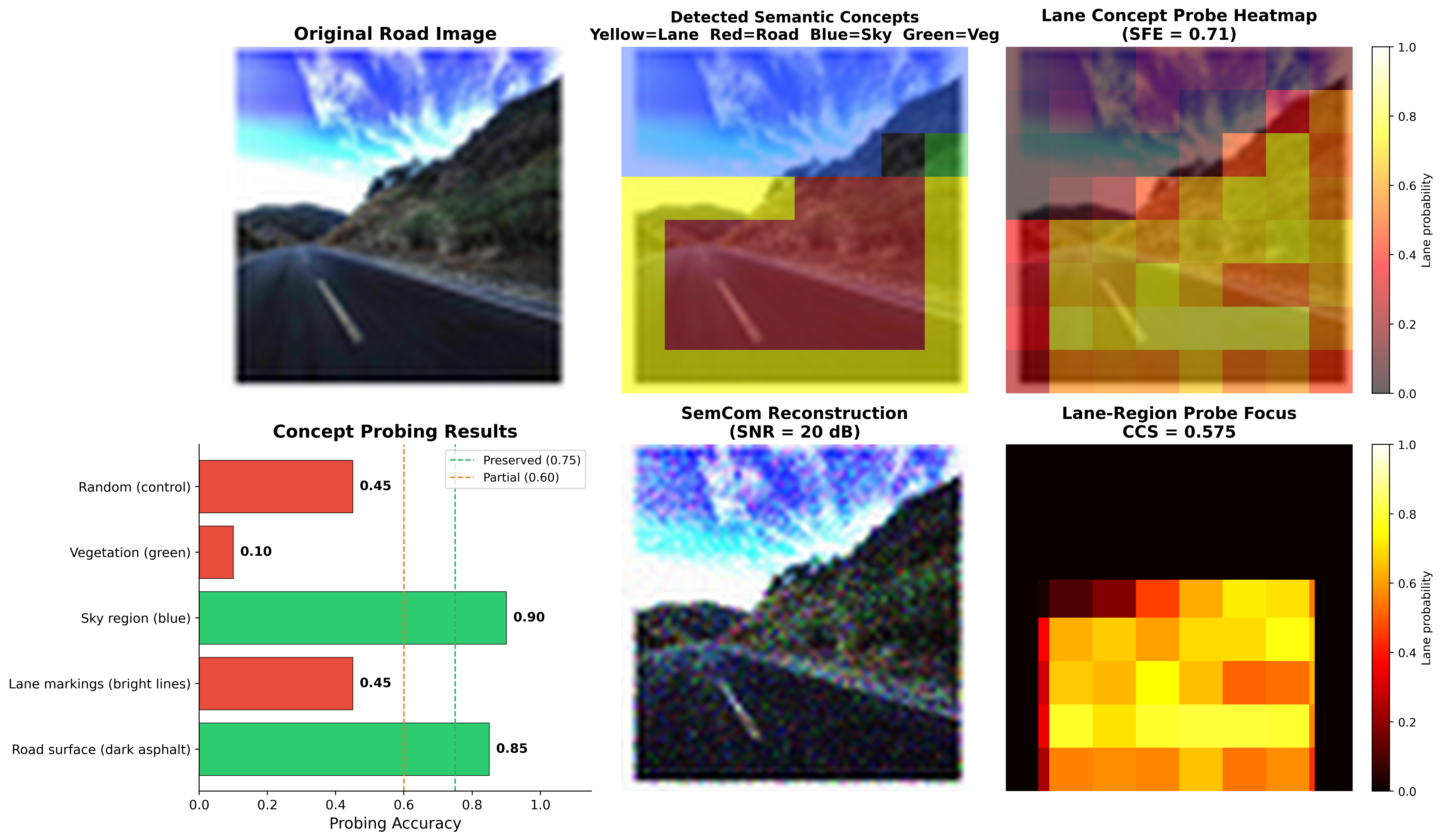}
    \caption{Concept probing of semantic features in latent space.}
    \label{fig:xai_f2}
\end{subfigure}
\vspace{0.4cm}

\begin{subfigure}[t]{0.43\textwidth}
    \centering
    \includegraphics[width=\textwidth]{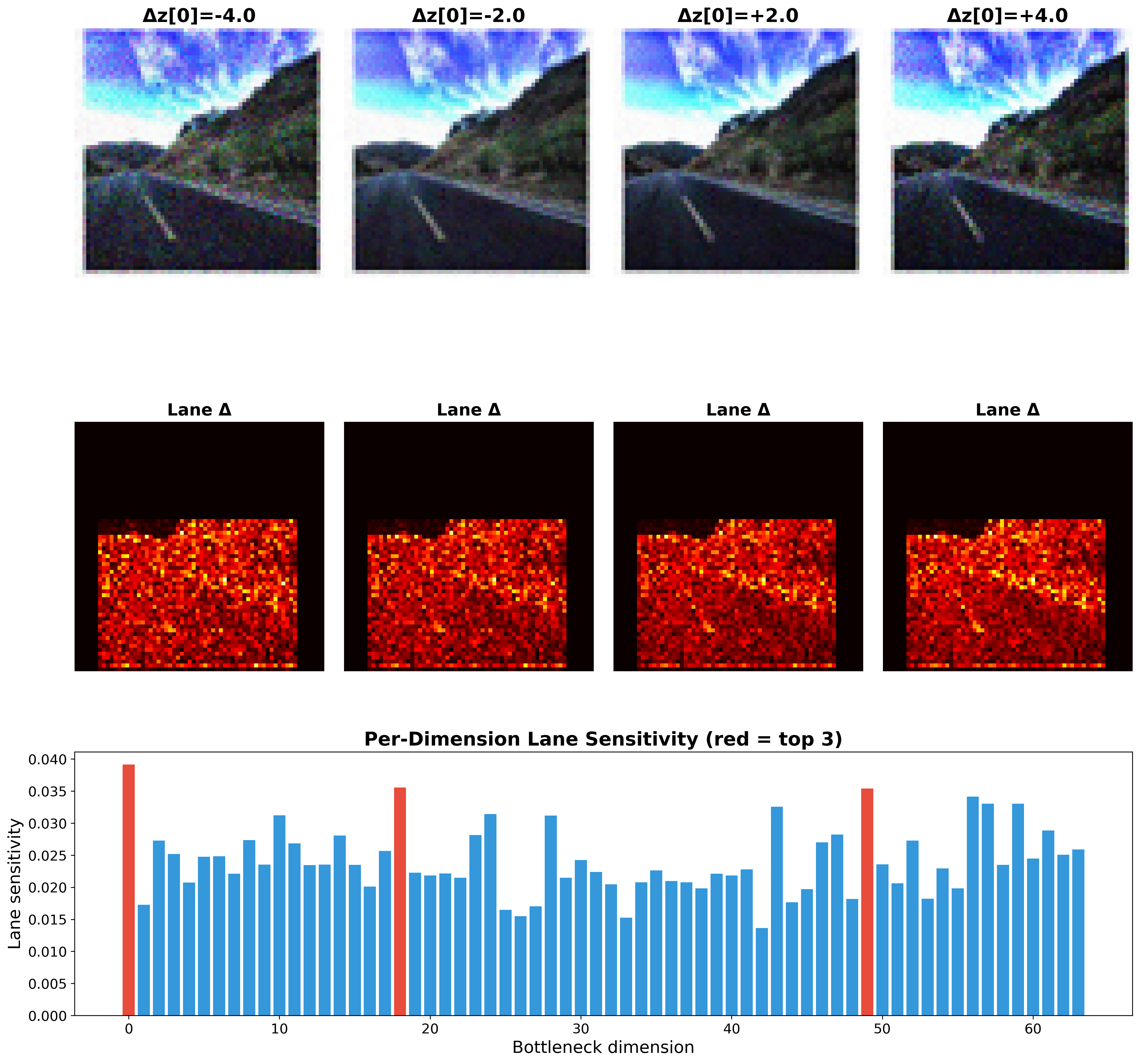}
    \caption{Counterfactual analysis of lane-sensitive latent dimensions.}
    \label{fig:xai_f3}
\end{subfigure}
\hfill
\begin{subfigure}[t]{0.43\textwidth}
    \centering
    \includegraphics[width=\textwidth]{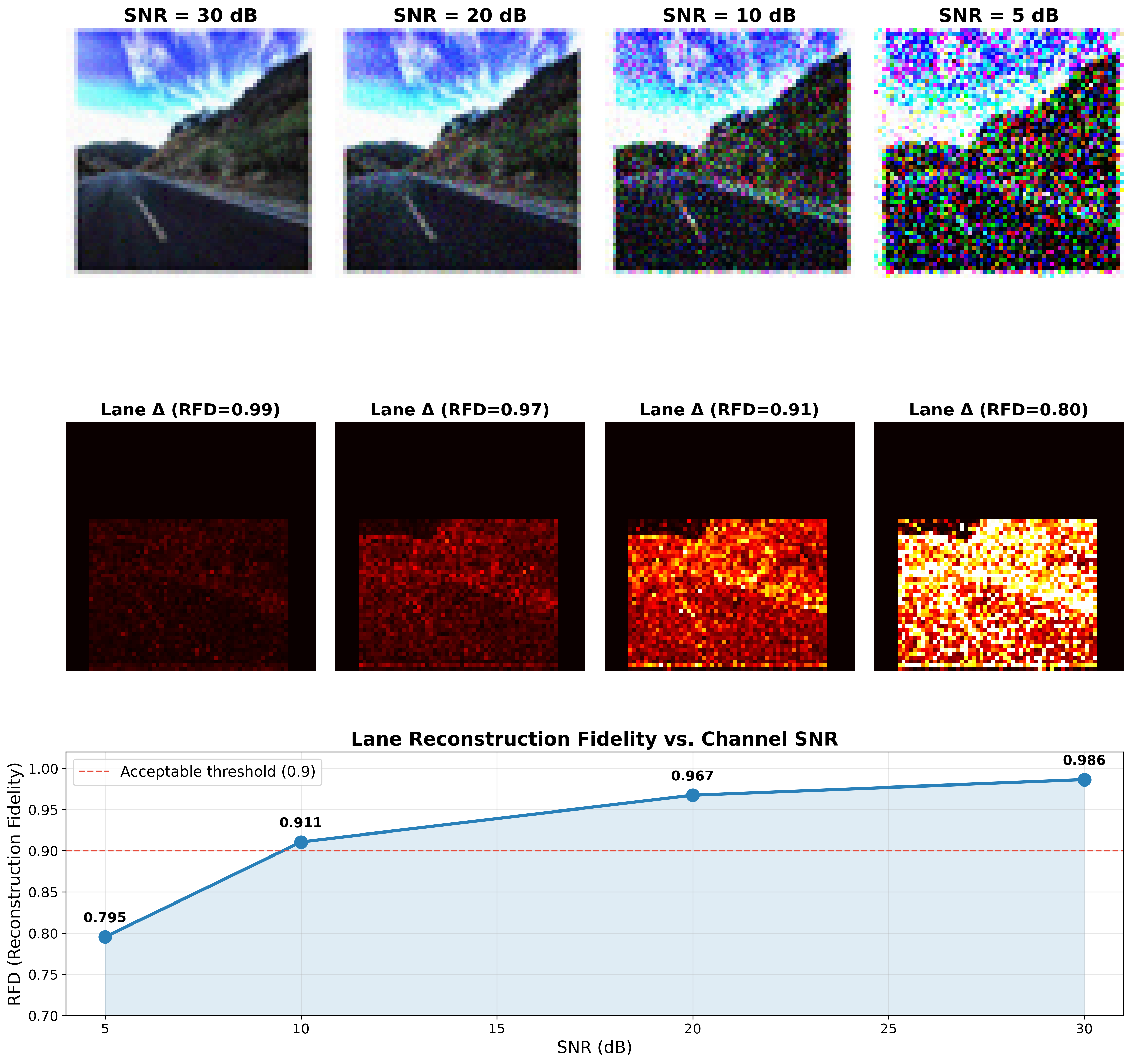}
    \caption{Degradation of lane fidelity across SNR levels, with per-panel RFD scores.}
    \label{fig:xai_f4_2}
\end{subfigure}
\vspace{0.4cm}
\begin{subfigure}[t]{0.43\textwidth}
    \centering
    \includegraphics[width=\textwidth]{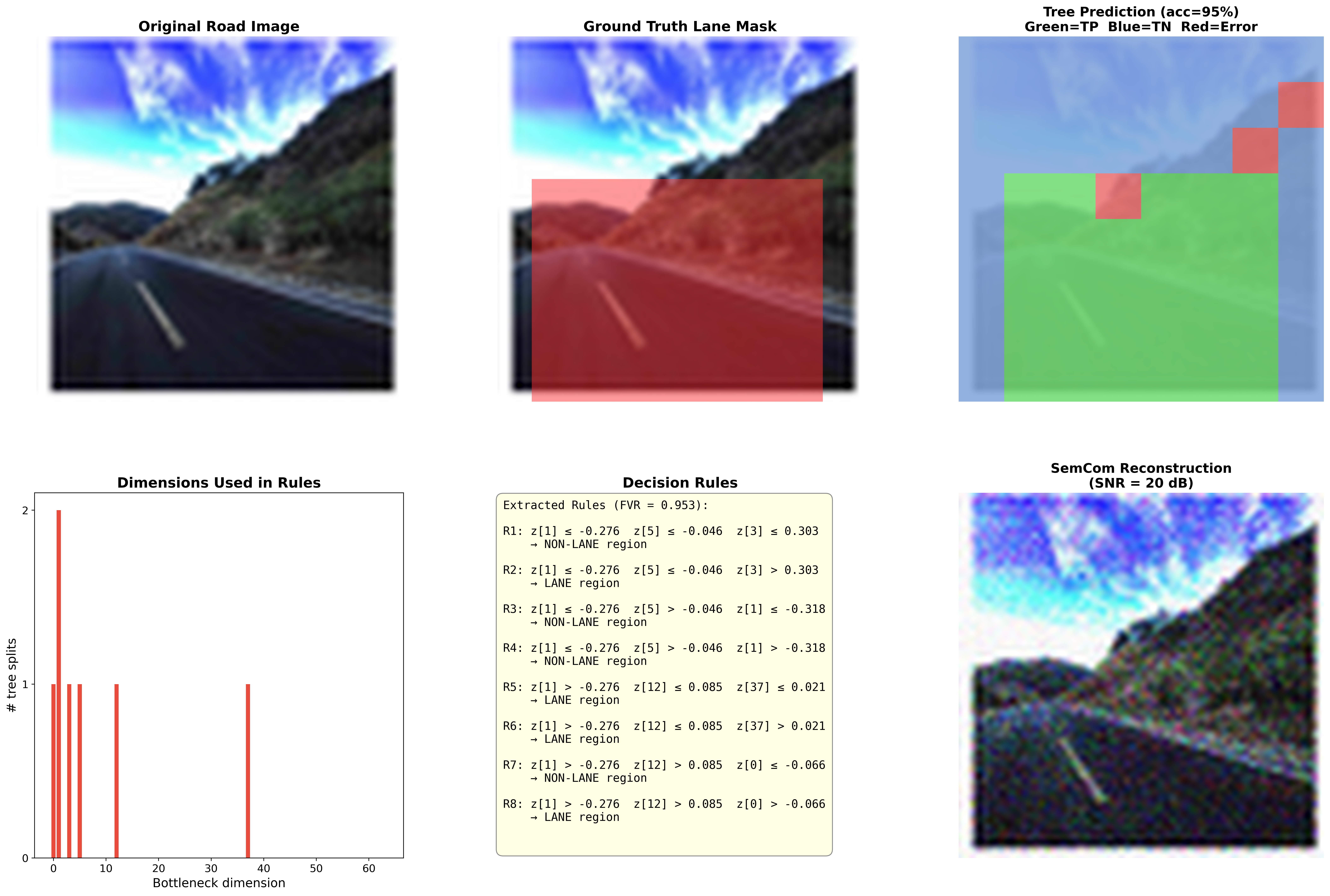}
    \caption{Interpretable rule extraction from bottleneck features.}
    \label{fig:xai_f5}
\end{subfigure}
\hfill
\begin{subfigure}[t]{0.43\textwidth}
    \centering
    \includegraphics[width=\textwidth]{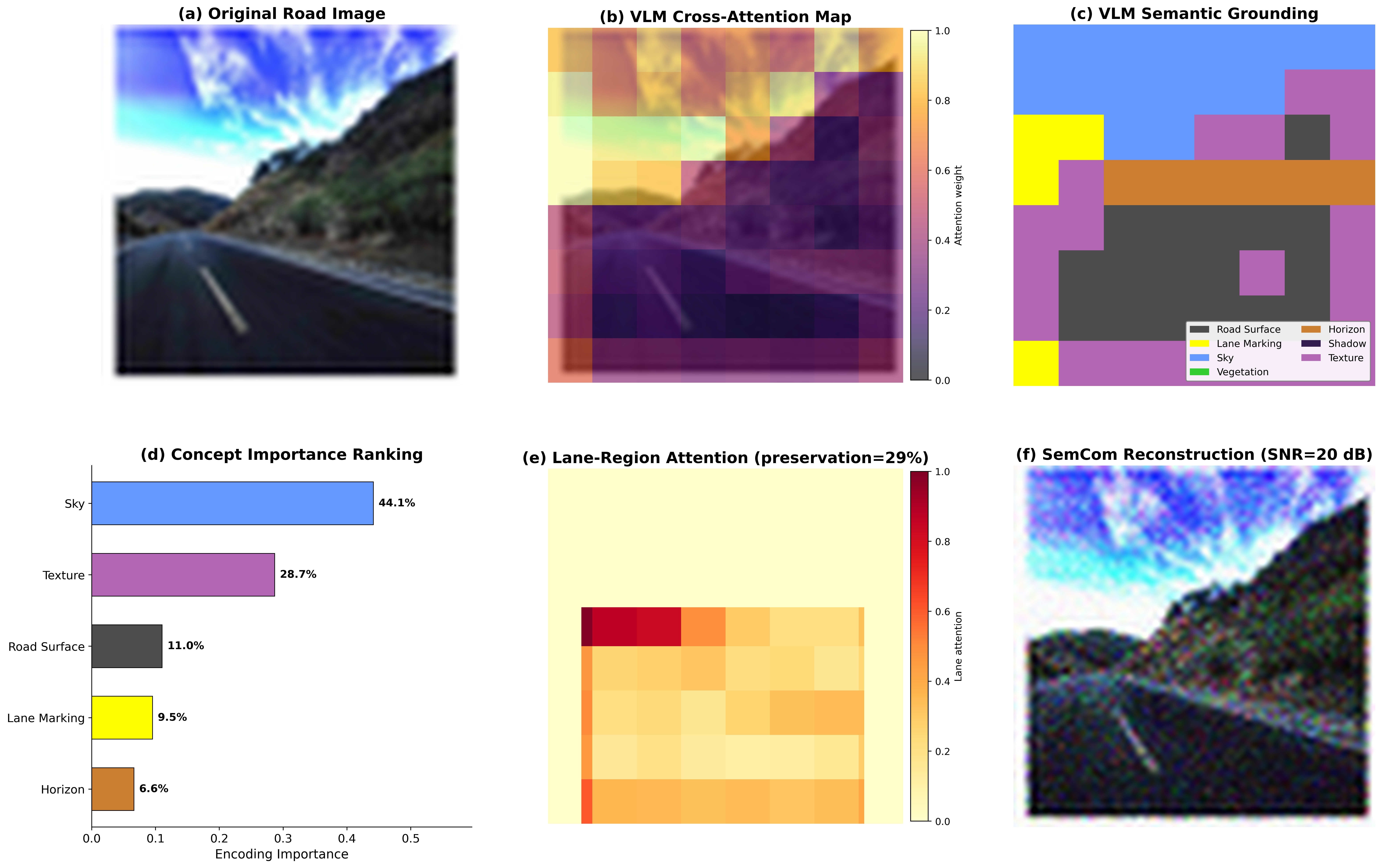}
    \caption{VLM-based explanation for semantic XAI.}
    \label{fig:xai_f6}
\end{subfigure}
\vspace{-0.5cm}
\caption{Experimental validation of the six XAI families for lane detection in semantic communication systems.}
\label{fig:xai_experimental_results}
\end{figure*}

Generative XAI methods \cite{higgins2017betavae} make the latent representation visually interpretable by directly decoding controlled manipulations of the bottleneck, for example, sweeping individual lane-sensitive dimensions or, as reported here, decoding the same bottleneck across channel SNR levels. As shown in Fig.~\ref{fig:xai_f4_2}, decoding clean latent representations under increasing channel noise captures the graceful degradation property of generative explanations, distinguishing this channel-level analysis from single-dimension latent sweeps. We evaluate the fidelity of reconstruction across SNR levels using the fidelity of reconstruction of decoded explanations (RFD), measured as the complement of the mean absolute pixel reconstruction error bounded within the lane-region mask. As shown in Fig.~\ref{fig:xai_f4_2}, RFD gracefully decreases from 0.986 at SNR~$= 30$\,dB to 0.802 at SNR~$= 5$\,dB, demonstrating that the autoencoder maintains high lane fidelity even under significant channel noise.

\vspace{-0.5cm}

\subsection{Formal Rule Extraction}

Formal explainability methods provide interpretable and verifiable decision rules that approximate the behavior of the semantic encoder. In this paper, we train a decision tree (max depth 3) on patch-level differential encodings $\Delta \mathbf{z}_k$ to classify patches as lane or non-lane. The tree achieves 95.3\% accuracy using only 6 of 64 bottleneck dimensions ($z[0], z[1], z[3], z[5], z[12], z[37]$), producing 8 human-readable rules. These rules constitute a semantic contract: a verifiable, auditable specification of how the encoder's bottleneck maps to lane detection. The formal verification rate (FVR) is FVR~$= 0.953$, defined as the classification accuracy of the extracted decision tree against the same heuristic lane mask used throughout this case study, i.e., the fraction of $8\times8$ patches correctly labeled lane/non-lane by the extracted rules, confirming that simple rules faithfully approximate the encoder's behavior. The sparsity of dimension usage (6 out of 64) indicates that lane information is concentrated in a small subset of the bottleneck, consistent with the concept probing findings. Fig.~\ref{fig:xai_f5} presents the full rule extraction results.

\subsection{Concept-Grounded and Natural Language Explanations}

We assume a VLM-based explainer following the general BLIP-2/LLaVA-style architecture \cite{li2023blip}: a vision encoder, a cross-attention module linking visual patches to the semantic bottleneck, a concept-grounding stage, and a language decoder. Rather than running large pretrained networks, we use a lightweight rule-based approach to demonstrate concept-level, natural-language explanations. Operating on the common $8\times8$ patch grid used by the other five families (Section~\ref{sec:xai_experiments}) ensures direct methodological comparability, while establishing an explicit template for integrating a full pretrained VLM as a direct extension. 

In VLM-based methods, a vision transformer first extracts patch-level visual features and computes cross-attention with the semantic bottleneck, revealing which image regions are prioritized during transmission. These attended regions are then grounded in semantic concepts, such as lane markings, road surfaces, and surrounding objects, before a language decoder generates structured textual explanations describing semantic preservation, reconstruction quality, and potential degradation. Unlike conventional saliency-based methods, which output pixel-level heatmaps that still require expert interpretation, this approach provides natural-language interpretations (e.g., ``lane markings: well preserved, encoder allocates 32\% of attention to lane-relevant regions'') at the concept level that are easily understandable by network operators, regulators, and end users, without specialized XAI training. As depicted in Fig. \ref{fig:xai_f6}, this framework offers a mechanism to enhance transparency, diagnosing semantic loss, and guiding the design of more reliable and trustworthy semantic communication systems; replacing the rule-based surrogate with a pretrained VLM would preserve this same interface while improving the linguistic quality and generalization of the generated explanations. As illustrated in Fig. \ref{fig:xai_experimental_results} cross-method insights emerge from the results:

\begin{itemize}
    \item \textbf{Sparse semantic encoding:} Counterfactual and rule extraction reveal that lane information is concentrated in a small subset of bottleneck dimensions. While the rule extraction method uses only 6 of 64 dimensions to achieve 95.3\% classification accuracy, the counterfactual method identifies the same dimensions as the most lane-sensitive.
    \item \textbf{Concept preservation hierarchy:} Concept-level probing shows that the encoder preserves coarse spatial concepts (road surface, sky) better than fine-grained features (lane markings, vegetation). This is consistent with the autoencoder's mean square error objective, which prioritizes large uniform regions over thin line features.
    \item \textbf{Reconciling CVR and Sparse Dominance:} A CVR of 1.0 means every bottleneck dimension noticeably affects image reconstruction, so none are completely inert. However, this does not contradict sparse encoding. While a few key dimensions drive critical semantic distinctions (like lane vs. non-lane regions), the remaining dimensions handle minor background variance (like overall brightness or contrast). In short, all dimensions influence the output, but only a few dictate core semantics.
    \item \textbf{Robust reconstruction:} The generative method shows that the RFD remains above 0.80 even at SNR~$= 5$\,dB, suggesting that the encoder learns a robust representation of noise suitable for practical channel conditions.
    \item \textbf{Human-centric interpretability:} Natural-language explanation methods translate latent semantic representations into grounded concepts and natural-language descriptions, making system behavior transparent and actionable for both technical and non-technical stakeholders.
\end{itemize}

These results validate the complementary nature of these XAI categories: attribution reveals what the encoder focuses on, concept probing audits which concepts survive compression, counterfactuals identify which bottleneck dimensions control lane semantics, generative explanations visualize the learned representation, rule extraction produces verifiable contracts for the encoder's behavior, and VLM-based methods translate semantic representations into human-understandable concepts and natural-language explanations. Comparing the six families along their communication relevance: attribution and counterfactual analysis are best suited to guiding UEP and adaptive bit allocation, since they directly rank input or latent dimensions by importance; concept probing and rule extraction are best suited to auditing and redesigning the encoder itself, since they expose which concepts and dimensions the network relies on; generative/visual methods are best suited to setting channel-adaptive rate or SNR operating points, since they show reconstruction degradation directly; and VLM-based explanations are best suited to operator-facing diagnostics and standardization, since they require no XAI expertise to interpret. These connections are diagnostic: each method explains an already-trained encoder, and turning them into deployed system gains, e.g., closed-loop UEP or encoder retraining, is a direction for future work rather than a claim of the present results.

\vspace{-0.3cm}

\section{Conclusion}


While semantic communication enables 6G by transmitting task-relevant meaning rather than raw bits, its reliance on opaque AI models limits interpretability. This paper presents a unified, communication-centric XAI framework spanning six complementary families. Using an image-based case study, we show how these methods uncover encoder behavior, concept preservation, latent causality, and rule verification. Furthermore, we map these insights to core network functions, such as UEP, encoder redesign, and standardization audits, transforming 6G semantic systems into interpretable, auditable architectures.

\section*{Acknowledgment}
This work has been supported by the NSERC Canada Research Chairs program, MITACS, and Ericsson.

\bibliographystyle{IEEEtran}
\bibliography{ref}
\end{document}